\documentclass[letterpaper]{article} 
\usepackage[preprint]{main}  
\usepackage[hyphens]{url}  
\usepackage{graphicx} 
\usepackage{natbib}  
\usepackage{caption} 
\usepackage{algorithm}
\usepackage{algorithmic}
\usepackage{amsmath}
\usepackage[table]{xcolor} 
\usepackage{array}

\usepackage{pifont}

\usepackage{newfloat}
\usepackage{listings}
\DeclareCaptionStyle{ruled}{labelfont=normalfont,labelsep=colon,strut=off} 
\floatstyle{ruled}
\newfloat{listing}{tb}{lst}{}
\floatname{listing}{Listing}

\usepackage{booktabs}

\usepackage{subcaption} 

\usepackage{overpic} 
\usepackage{amsmath}
\usepackage{amsfonts}
\usepackage{amssymb}
\usepackage{booktabs}
\usepackage{multirow}
\usepackage{cleveref}

\title{Query-Based Flow Matching for Text-Guided Crowd Velocity Field Generation}
\author{
    Ziyi Chang, Julien Pettre\corresponding
}
\affiliations{
    Inria Rennes, 35042, France
}

\begin{document}

\maketitle

\begin{abstract}
Animating crowds requires tools that allow designers to specify collective behavior quickly when given different scene layouts. Natural language is a promising control interface for this setting because it can express route-level intent at different granularities, from moving between regions to passing landmarks or changing flow near local scene structures. We study language-guided generation of group-level crowd velocity fields, which provide compact simulator-ready control signals. Existing text-driven methods commonly optimize such fields as dense two-channel images, but the dense objective does not explicitly prioritize spatially informative locations such as turns, bottlenecks, and obstacle-adjacent transitions. Our empirical analysis reveals that crowd velocity fields are locally coherent but spatially heterogeneous. Motivated by such findings, we present complexity-aware local flow matching, a query-based generative framework that predicts the velocity at each grid position from a textual description. A target-derived complexity-aware query distribution allocates additional training queries to spatially informative locations. Experiments show that our method achieves superior performance over other methods. Specifically, its ATD reductions reach $62.9\%$ in obstacle-rich scenes and $13.1\%$ in multi-group scenes, respectively, demonstrating particularly strong overall performance in these challenging settings.
\end{abstract}

\section{Introduction}

Crowd animation supports applications ranging from films and games to facility design, event planning, evacuation analysis, and digital-twin what-if studies~\cite{lemonari2022authoring}. These applications often require explicit control over collective routes: a group should enter from one region, pass specified landmarks or obstacles on instructed sides, and leave through another region. Directly specifying every agent trajectory is inconvenient for a large crowd and can become infeasible as the number of agents grows. Prior crowd and multi-agent studies therefore commonly organize agents into groups whose members share similar goals~\cite{kim2004selforganization,kim2016interactiveadaptive,luo2021grpavoid}. This group abstraction provides a practical unit of control, while a simulator handles individual paths, local interactions, and obstacle negotiation. Natural language provides the most natural interface for users to express such group-level intent, from a coarse start-to-goal request to a landmark-relative route constraint. It also allows an instruction to be edited without manually changing individual trajectories or unrelated parts of the scenario. These application requirements make both accuracy and controllability essential for language-guided group motion in practical crowd simulation systems.

Existing crowd pipelines do not yet provide both properties. Navigation methods derive paths or guiding fields from origins, destinations, and environment geometry~\cite{pettre2005navigation,treuille2006continuum,patil2010directing}, but the planner typically selects the route; enforcing an intermediate passage or a specified side of a landmark requires redesigning waypoints or objectives. Sketch-based curves and editable group controls~\cite{oshita2009sketch,kim2014interactive} expose route choices more directly, but require increasing manual effort for elaborate scenes and multiple groups. FieldDiffusion~\cite{fielddiffusion} takes an important step by generating group-level velocity fields from text, thereby connecting language instructions to a downstream simulator. However, its dense image-generation objective does not explicitly prioritize locations where route decisions occur. Its generated fields have substantially higher trajectory deviation due to inaccurate velocity prediction, undermining its controllability and overall simulation quality. The remaining problem is therefore to translate language-specified route constraints into accurate, simulator-ready fields.

Our empirical analysis indicates that crowd velocity fields exhibit local directional coherence with field-level spatial heterogeneity. Specifically, velocities at nearby positions are more similar than those at distant or randomly paired positions; contiguous patches account for substantially more between-region directional variance than spatially permuted controls; and obstacle-adjacent velocities preferentially align with local boundary tangents. These findings imply two modeling requirements. First, each prediction needs to capture geometry-dependent local motion while retaining the global route context specified by the start--goal configuration and language instruction. Second, training should allocate additional supervision to spatially informative positions while maintaining coverage of the full field. These considerations lead directly to our grid-query formulation and complexity-aware sampling strategy.

We address these challenges with complexity-aware local flow matching, as illustrated in Figure~\ref{fig:method_overview}. A shared conditional flow decoder generates the velocity at each queried grid position from its noisy velocity, allowing the model to represent location-specific motion. Each query is conditioned on signed-distance geometry, group-specific start-goal structure, textual instructions, and features sampled from multi-scale scene representations, thereby combining local geometric evidence with global route context. Linearly interpolated environment features provide scene context at each grid position, and shared deterministic conditioning encourages route-level consistency across independently decoded positions. During training, a target-derived complexity map combines motion derivatives, deviation from direct goal seeking, and local directional diversity to concentrate queries on spatially informative locations while retaining coverage elsewhere. The model achieves superior performance when compared with other methods, and shows particularly strong overall performance in obstacle-rich and multi-group scenes.

In summary, our contributions are as follows:
\begin{itemize}
    \item We identify local coherence, spatial heterogeneity, and geometry-conditioned structure through an empirical analysis of crowd velocity fields, clarifying the challenges of language-guided field generation.
    \item We introduce grid-query-based conditional flow matching with multi-scale environment, start-goal, and language conditioning, together with a target-derived complexity-aware query distribution.
    \item Quantitative and qualitative experiments show our method achieves superior performance on all three aggregate metrics, leading to better controllability of textual description and trajectory accuracy in crowd simulation.
\end{itemize}

\section{Related Work}

We organize the literature around three components of our problem: authoring and simulating crowd, generating motion from texts, and learning query-based generative fields.

\subsection{Crowd Authoring and Simulation}

Crowd-authoring methods expose collective motion through structured control units. Group-based crowd and multi-agent formulations organize agents with related goals or behaviors into coherent units~\cite{kim2004selforganization,kim2016interactiveadaptive,luo2021grpavoid}. Navigation graphs support route search over complex terrain~\cite{pettre2005navigation}, sketch-based interfaces convert drawn curves into crowd motion~\cite{oshita2009sketch}, and editable cages manipulate existing group animations coherently~\cite{kim2014interactive}. These interfaces provide direct control, but users still need to construct or refine scene-specific routes. Data-driven crowd models reduce manual specification of individual reactions, while high-level navigation intent is typically supplied separately. \cite{lemonari2022authoring} comprehensively discusses these authoring paradigms. Crowd simulators commonly separate high-level guidance from agent-level interaction. Continuum and navigation-field methods encode shared preferred motion as a spatial field~\cite{treuille2006continuum,patil2010directing}, while local planners such as RVO resolve short-range interactions~\cite{vandenberg2008rvo}. Our method focuses on data-driven scene-level fields for crowd simulation.

\subsection{Language-Guided Crowd and Motion Generation}

Language and conditional generation support crowd control at several output levels. Trace and Pace generates controllable pedestrian trajectories~\cite{rempe2023trace}, while PACER+ follows prescribed trajectories and uses language to control pedestrian motion content~\cite{wang2024pacer}. Related generative models produce multi-agent traffic futures~\cite{zhong2023guided}. At the collective level, CrowdMoGen uses text and an LLM to plan groups and synthesize their motions~\cite{cao2026crowdmogen}, and Gen-C generates high-level crowd actions and interactions under language conditioning~\cite{panayiotou2026genc}. CrowdVLA instead maps visual and language observations to motion skills for individual agents~\cite{hwang2026crowdvla}. These methods generate trajectories, articulated motions, high-level behaviors, or agent actions, whereas our output is a group-level velocity field used as guidance by a downstream simulator. FieldDiffusion~\cite{fielddiffusion}, uses conditional diffusion to generate dense velocity fields. Our work instead studies query-based generation motivated by the local directional coherence and field-level spatial heterogeneity of crowd velocity fields.

\subsection{Query-Based Generative Modeling}

Early query-based generative field modeling builds on deterministic spatial representations that decode signal values at selected locations~\cite{saito2019pifu,saito2020pifuhd}. LIIF, for example, combines a query location with locally sampled image features to reconstruct a single value~\cite{chen2021learning}. This location-wise decoding paradigm represents spatially varying signals without requiring a dense output head, but LIIF itself is deterministic rather than generative.

Generative image models extend location-wise decoding with shared latent variables. COCO-GAN synthesizes spatially conditioned image patches and enforces coherence after assembly~\cite{lin2019cocogan}. CIPS predicts individual pixels from their locations and a shared latent code~\cite{anokhin2021cips}, while INR-GAN uses implicit decoders for adversarial image generation~\cite{skorokhodov2021inrgan}. These approaches demonstrate that outputs generated at separate spatial queries can form coherent samples when coupled through shared conditioning, although their primary objective is image appearance synthesis.

Beyond images, query-based generative modeling has been extended to functions
and fields. FunkNN combines a discrete generator with learned neural
interpolation to produce functions that can be evaluated at selected spatial
queries~\cite{khorashadizadeh2023funknn}. Neural Diffusion Processes model
function distributions through finite marginals evaluated at query
sets~\cite{dutordoir2023ndp}, while Diffusion Probabilistic Fields directly
learns distributions over field-valued data~\cite{zhuang2023dpf}. Our work leverages with grid-position decoding to generate text-guided crowd velocity fields under shared scene and text conditioning.

\section{Empirical Analysis of Local Coherence and Spatial Heterogeneity}
\label{sec:heterogeneity}

We examine whether the target velocity fields exhibit two complementary spatial properties: local directional coherence and field-level spatial heterogeneity. Local coherence means that nearby grid positions tend to have similar velocity directions, whereas spatial heterogeneity means that coherent motion regimes vary across regions within the same field. We further examine whether these regional variations are systematically associated with obstacle geometry. The analysis is independent of our model and complexity formulation. We analyze velocity fields data from ~\cite{fielddiffusion}, using 3,600 raw ground-truth group fields obtained by sampling 200 cases for each obstacle count from zero to five and retaining all groups. Directional statistics exclude zero-length vectors. For directional similarity, we compare axis-aligned pairs with randomly selected valid-cell pairs. For the regional and geometry analyses, we spatially permute valid vectors within each field. This permutation preserves the marginal velocity distribution while removing spatial organization.

\begin{figure}[htbp]
    \centering
    \includegraphics[width=\linewidth]{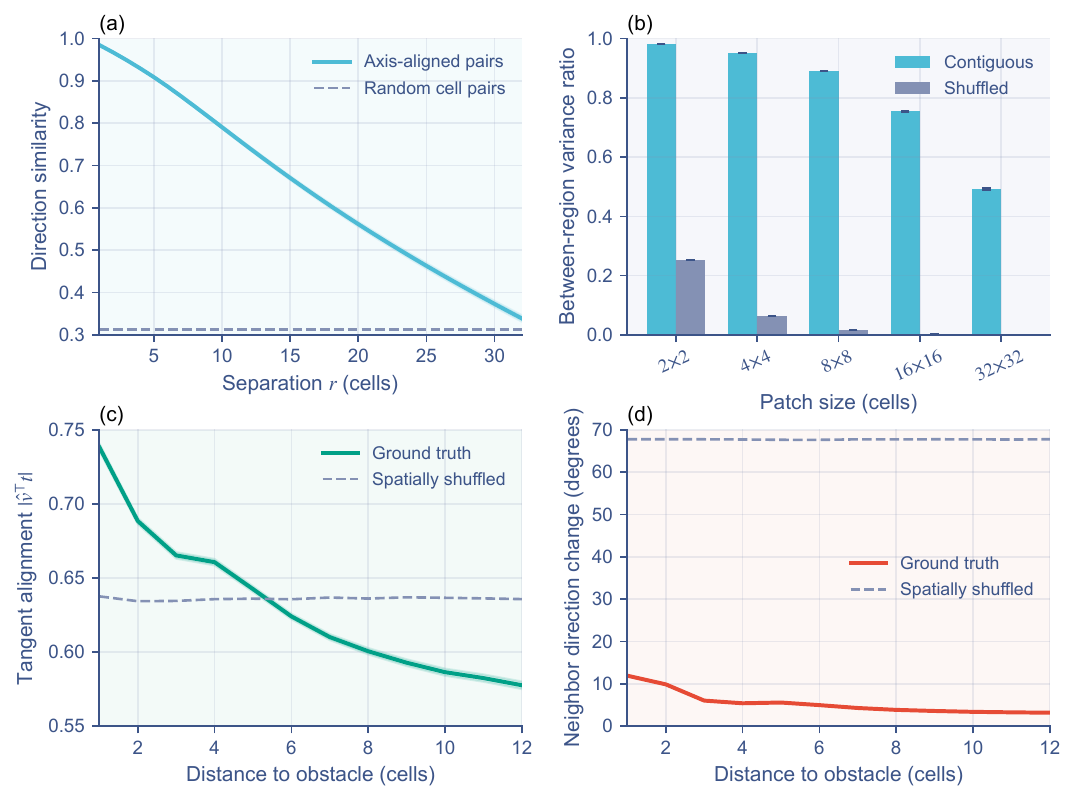}
    \caption{Empirical analysis of local coherence and spatial heterogeneity. (a) Directional similarity decreases with spatial separation,
    whereas randomly paired cells show substantially weaker agreement.
    (b) Contiguous regions retain considerably greater between-region variance
    than spatially shuffled regions across patch sizes. (c) Velocities near
    obstacles preferentially align with obstacle tangents. (d) Neighboring
    directions change more strongly near obstacles, while the
    spatially shuffled control removes this geometry-dependent structure.
    Shaded bands and error bars denote 95\% cluster-bootstrap confidence
    intervals over scenes.}
    \label{fig:empirical}
    {\phantomsubcaption\label{fig:empirical-a}}
    {\phantomsubcaption\label{fig:empirical-b}}
    {\phantomsubcaption\label{fig:empirical-c}}
    {\phantomsubcaption\label{fig:empirical-d}}
\end{figure}

\paragraph{Spatial dependence and regional variation.}
Let $\widehat{\mathbf V}(\mathbf{x})$ denote the unit direction of a nonzero velocity at location $\mathbf{x}$. For axis-aligned cell pairs separated by $r$, we measure
\[
 C_\theta(r)=
 \mathbb{E}_{\|\mathbf{x}-\mathbf{y}\|=r}
 [\widehat{\mathbf V}(\mathbf{x})^\top
  \widehat{\mathbf V}(\mathbf{y})].
\]
Figure~\ref{fig:empirical-a} shows that directional similarity decreases monotonically from $0.985$ at one cell to $0.648$ at 16 cells and $0.339$ at 32 cells, approaching the random-pair baseline of $0.313$. Thus, nearby velocities exhibit strong local directional coherence, and this coherence weakens with spatial separation.

Since distance dependence alone does not establish that distinct regions exhibit different motion regimes, we therefore partition each field into contiguous $s\times s$ patches. Let $\bar{\mathbf V}_p$ and $\bar{\mathbf V}$ denote the mean direction in patch $p$ and over the full field, respectively, and define
\begin{align}
 B_s&=\sum_p n_p\|\bar{\mathbf V}_p-\bar{\mathbf V}\|_2^2,\\
 W_s&=\sum_p\sum_{\mathbf{x}\in p}
 \|\widehat{\mathbf V}(\mathbf{x})-\bar{\mathbf V}_p\|_2^2,
\end{align}
to report the between-region variance ratio $B_s/(B_s+W_s)$. Figure~\ref{fig:empirical-b} compares the true contiguous partition with the same vectors randomly reassigned to valid cells. At patch sizes $8\times8$ and $16\times16$, contiguous regions explain $0.891$ and $0.754$ of the directional variance, whereas the shuffled controls explain only $0.016$ and $0.004$. The large gap persists across patch sizes, showing that the field is not merely globally smooth and contains spatially localized, internally coherent regions with different mean directions.

\paragraph{Geometry-conditioned locality.}
Having established local coherence and between-region variation, we next examine whether this spatial heterogeneity is systematically associated with scene geometry. For each walkable cell, we compute the distance to its nearest obstacle. The normalized gradient of the obstacle distance transform gives the local boundary normal $\mathbf{n}$; as in our implementation, we rotate it by $90^\circ$ to obtain the tangent $\mathbf{t}=[-n_y,n_x]$. Figure~\ref{fig:empirical-c} reports the alignment $|\widehat{\mathbf V}^{\top}\mathbf{t}|$. At one cell from an obstacle, alignment reaches $0.738$, compared with $0.638$ after spatial shuffling, and progressively decreases away from the boundary. In the analyzed fields, velocities near obstacles therefore follow local boundary geometry rather than merely the field-level direction distribution.

Figure~\ref{fig:empirical-d} further measures the mean angular difference between neighboring non-zero velocities. In the ground-truth fields, it is largest near obstacle boundaries ($11.9^\circ$) and decreases to $3.2^\circ$ at 12 cells, revealing that sharper directional adaptation is spatially concentrated near geometry. The shuffled control remains near $67.8^\circ$ across all distances: destroying spatial arrangement eliminates both local coherence and its dependence on obstacle proximity.

The four measurements in Figure~\ref{fig:empirical} show that crowd fields are locally coherent but spatially heterogeneous across the field. Nearby velocities form coherent directional regimes, while these regimes vary across regions and adapt systematically to obstacle geometry. These findings motivate query-based decoding with shared multi-scale context. Individual queries represent local information, while shared scene and language features provide broader route context. The spatial concentration of directional variation further motivates allocating additional training queries to informative regions.

\begin{figure}[htbp]
    \centering
    \includegraphics[width=\linewidth]{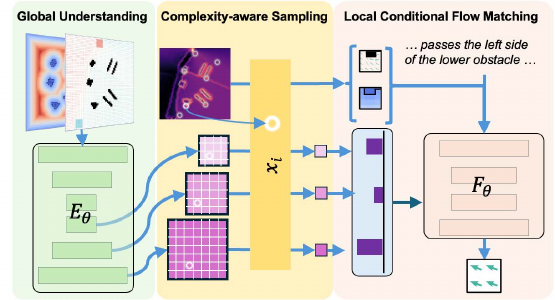}
    \caption{Overview of complexity-aware local flow matching. Multi-scale scene features are extracted from the semantic layout and signed-distance geometry. The complexity distribution selects informative query positions and retrieve their local context from multi-scale scene features. The shared decoder performs conditional flow matching at each sampled query and produces the velocity at queried position for downstream crowd simulation.}
    \label{fig:method_overview}
\end{figure}

\section{Methodology}

Figure~\ref{fig:method_overview} summarizes the framework. Motivated by the findings of empirical analysis in Section~\ref{sec:heterogeneity}, i.e., velocity fields contain coherent local regimes that vary across space and respond to nearby geometry, we therefore make the queried grid position the unit of generation while sharing multi-scale environment and language context across all queries.

\subsection{Problem Formulation}

Let $\mathbf{S}\in\mathbb{R}^{H\times W\times C_s}$ denote the semantic map, $\mathbf{D}\in\mathbb{R}^{H\times W\times C_d}$ its signed-distance channels, $\mathbf{G}\in\mathbb{R}^{H\times W\times2}$ the start and goal distributions of one crowd group, and $\tau$ its language instruction. The target $\mathbf{V}\in\mathbb{R}^{H\times W\times2}$ assigns a preferred velocity $\mathbf{V}(\mathbf{x})$ to each grid position $\mathbf{x}$. We use $H=W=64$ and define the complete set of grid indices as $\Omega=\{1,\ldots,H\}\times\{1,\ldots,W\}$, including obstacle cells whose target velocities are zero. For a multi-group scene, the semantic map $\mathbf{S}$ and signed-distance channels $\mathbf{D}$ are the same for all groups, whereas $\mathbf{G}$ and $\tau$ are group-specific. We concatenate the spatial conditions as $\mathbf{X}=\operatorname{Concat}(\mathbf{S},\mathbf{D},\mathbf{G})$. A global multi-stage encoder produces $\{\mathbf{E}_{64},\mathbf{E}_{32},\mathbf{E}_{16},\mathbf{E}_{8}\}$. We use the same encoder parameters for every group, but the complete feature maps are computed separately because $\mathbf{G}$ differs. Rather than predicting the full field as a single dense output, we model the velocity distribution at each queried grid position, conditioned on $\mathbf{S}$, $\mathbf{D}$, $\mathbf{G}$, and $\tau$, and assemble the resulting values over the grid.

\subsection{Local Conditional Flow Matching}

Instead of predicting velocity field as a dense single output tensor, we instead define a shared generative process evaluated at queried grid positions. Let $\mathbf{x}_i\in\Omega$ be a grid position, $\mathbf{v}_i=\mathbf{V}(\mathbf{x}_i)$ its target vector. At $\mathbf{x}_i$, bilinear sampling from each global feature map yields $\mathbf{e}_{i,s}=\operatorname{Bilinear}(\mathbf{E}_s,\mathbf{x}_i)$. A grid-position-conditioned softmax gate assigns one weight to each scale, and the weighted sum of the projected scale features forms $\mathbf{e}_i$. We directly sample $\mathbf{D}$ to obtain a fine geometric descriptor $\mathbf{d}_i$, and set the environment context to $\mathbf{c}_i=[\mathbf{e}_i,\mathbf{d}_i]$. Fine features constrain nearby motion, whereas coarse features provide route-level context. The textual tokens are $\mathbf{T}=A_\omega(E_{\mathrm{CLIP}}(\tau))$, where the CLIP encoder~\cite{radford2021learning} is frozen and $A_\omega$ is trainable.

We sample a Gaussian source $\boldsymbol{\epsilon}_i\sim\mathcal{N}(\mathbf{0},\mathbf{I}_2)$ and a time $t\sim\mathcal{U}[0,1]$, then connect source and target by the linear conditional path
\begin{align}
    \mathbf{z}_i(t)
        &= (1-t)\boldsymbol{\epsilon}_i+t\mathbf{v}_i,\\
    \mathbf{u}_i^\star
        &= \frac{\mathrm{d}\mathbf{z}_i(t)}{\mathrm{d}t}
         = \mathbf{v}_i-\boldsymbol{\epsilon}_i.
\end{align}
The decoder learns the transport vector at each point on this path:
\[
    \widehat{\mathbf{u}}_i
    =F_\theta\!\left(
        \mathbf{z}_i(t),t,\phi(\mathbf{x}_i),
        \mathbf{c}_i,\mathbf{T}
    \right).
\]
Here, $\phi(\mathbf{x}_i)$ explicitly encodes the queried grid position, so the query formulation supplies position information while permitting selective spatial supervision. The current state $\mathbf{z}_i(t)$ represents the velocity being transported, while $\mathbf{c}_i$ provides both local obstacle geometry and coarse route context. Thus, the decoder predicts a condition-dependent transport field rather than directly regressing the target velocity. Each position receives context bilinearly sampled from the same global multi-scale feature maps for that group. Although the positions are decoded independently, shared deterministic conditioning encourages route-level consistency across independently decoded positions.

Given a sampled query set $\mathcal{Q}$, the conditional flow-matching loss is
\[
    \mathcal{L}_{\mathrm{FM}}
    =\mathbb{E}\left[
        \frac{1}{|\mathcal{Q}|}\sum_{\mathbf{x}_i\in\mathcal{Q}}
        \left\|\widehat{\mathbf{u}}_i-
        \mathbf{u}_i^\star\right\|_2^2
    \right],
\]
where the expectation covers training examples, sampled locations, times, and Gaussian sources. Because a location can be decoded independently once the shared conditions are encoded, $\mathcal{Q}$ need not contain the full grid. This property enables the complexity-aware sampling distribution below.

\subsection{Complexity-Aware Sampling}

The empirical analysis shows that the field contains substantial local redundancy together with spatially concentrated transitions. Motivated by the findings, we derive a sampling distribution from three complementary properties of the target field. Each property captures a different aspect why a local vector can be informative: it changes rapidly, it departs from a simple goal-seeking prior, or it lies near multiple competing headings. The sampling strategy is pre-computed only once from training targets.

Let $\operatorname{Norm}(c)$ denote min-max normalization of a scalar map over the full domain $\Omega$, with a small denominator constant $\delta$. The motion derivative score (MDS) captures local vector variation:
\[
    C_{\mathrm{MDS}}(\mathbf{x})
    =\operatorname{Norm}\!\left(
        \|\nabla\mathbf{V}(\mathbf{x})\|_{F}
    \right),
\]
where finite differences are evaluated on the complete grid. MDS emphasizes
sharp turns and abrupt changes in speed or direction, including transitions
across obstacle boundaries.

MDS alone cannot distinguish a difficult route from an abrupt but goal-consistent speed change. We therefore introduce the path deviation score (PDS). Let $\mathbf{g}$ be the goal-distribution centroid. The normalized heading and direct goal direction are
\[
\begin{aligned}
    \bar{\mathbf{v}}(\mathbf{x})
    &=\frac{\mathbf{V}(\mathbf{x})}
    {\|\mathbf{V}(\mathbf{x})\|_2+\delta},\\
    \mathbf{r}(\mathbf{x})
    &=\frac{\mathbf{g}-\mathbf{x}}
    {\|\mathbf{g}-\mathbf{x}\|_2+\delta}.
\end{aligned}
\]
Let $a(\mathbf{x})=\operatorname{clip}(\bar{\mathbf{v}}(\mathbf{x})^\top\mathbf{r}(\mathbf{x}),-1,1)$ denote their clipped directional alignment. The corresponding deviation score is
\[
    C_{\mathrm{PDS}}(\mathbf{x})
    =\operatorname{Norm}\!\left(1-a(\mathbf{x})\right).
\]
It is high where obstacle avoidance or the text-specified route lead to detours. PDS consequently favors locations where correct motion requires interpreting environment structure rather than merely pointing toward the destination.

Finally, the group direction diversity score (GDS) detects locally competing headings through circular dispersion in a $5\times5$ neighborhood $\mathcal{N}(\mathbf{x})$. While MDS focuses on differential change, GDS responds to neighborhood ambiguity. Let $\theta(\mathbf{x})=\operatorname{atan2}(V_y(\mathbf{x}),V_x(\mathbf{x}))$, and let $\mathbf{q}(\mathbf{x})$ be the mean of the unit direction vectors $[\sin\theta(\mathbf{y}),\cos\theta(\mathbf{y})]$ over $\mathbf{y}\in\mathcal{N}(\mathbf{x})$. We define
\[
    C_{\mathrm{GDS}}(\mathbf{x})
    =\operatorname{Norm}\!\left(
        1-\|\mathbf{q}(\mathbf{x})\|_2
    \right).
\]
Parallel headings yield a resultant length near one and low GDS; diverging or intersecting headings shorten the resultant and increase GDS. All three maps are computed over the full spatial domain to reflect the boundary of obstacles.

The final complexity map is
\[
\begin{aligned}
    C_{\mathrm{raw}}(\mathbf{x})
    &=w_m C_{\mathrm{MDS}}(\mathbf{x})
      +w_p C_{\mathrm{PDS}}(\mathbf{x})\\
    &\quad+w_g C_{\mathrm{GDS}}(\mathbf{x}),\\
    C(\mathbf{x})
    &=\operatorname{Norm}\!\left(C_{\mathrm{raw}}(\mathbf{x})\right),
\end{aligned}
\]
where $w_m+w_p+w_g=1$; our default is $(0.65,0.21,0.14)$.

\begin{figure}[htbp]
    \centering
    \includegraphics[width=\linewidth]{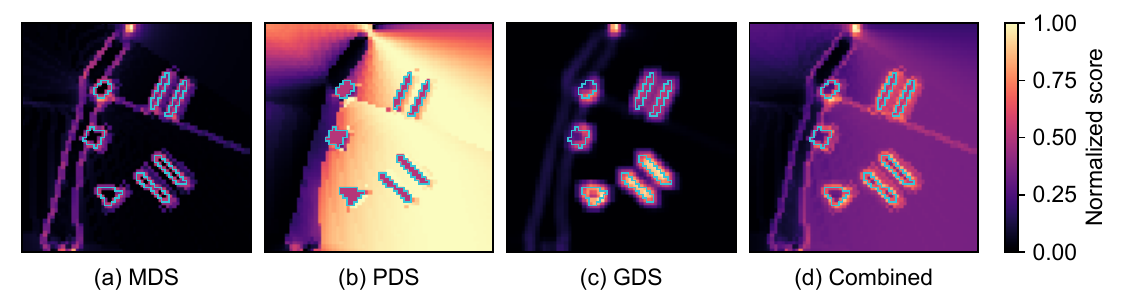}
    \caption{Qualitative visualization of the complexity scores. Cyan contours mark obstacle boundaries.. \subref{fig:complexity-scores-a} MDS highlights sharp motion changes. \subref{fig:complexity-scores-b} PDS captures deviation from the direct goal direction. \subref{fig:complexity-scores-c} GDS emphasizes local directional diversity. \subref{fig:complexity-scores-d} The combined map assigns high sampling priority to turns and obstacle-adjacent regions while retaining broader path-level structure.}
    \label{fig:complexity_scores}
    {\phantomsubcaption\label{fig:complexity-scores-a}}
    {\phantomsubcaption\label{fig:complexity-scores-b}}
    {\phantomsubcaption\label{fig:complexity-scores-c}}
    {\phantomsubcaption\label{fig:complexity-scores-d}}
\end{figure}

Figure~\ref{fig:complexity_scores} visualizes the spatial responses of the three components and illustrates how the three scores emphasize complementary aspects of the target field. MDS, as presented in Figure~\ref{fig:complexity-scores-a}, responds sparsely to sharp velocity transitions and turning structures. PDS, as shown in Figure~\ref{fig:complexity-scores-b}, produces a broader response where obstacle-induced detours disagree with direct goal seeking. GDS, as illustrated in Figure~\ref{fig:complexity-scores-c}, returns to a localized pattern, emphasizing obstacle neighborhoods in which nearby headings become diverse. Their weighted combination, as demonstrated by Figure~\ref{fig:complexity-scores-d}, retains these boundary- and turn-sensitive peaks while also preserving the route-level information captured by PDS.

For $\mathbf{x}\in\Omega$, we convert the combined map into a query distribution with a uniform floor:
\[
    P_C(\mathbf{x})
    =\frac{C(\mathbf{x})+\eta}
    {\sum_{\mathbf{y}\in\Omega}(C(\mathbf{y})+\eta)},
\]
where $\eta>0$. We sample $N=1{,}024$ queries per example and optimize the unweighted average of their flow losses. The floor $\eta$ prevents smooth regions from disappearing.

\section{Experiments}

We first describe the dataset, baselines, metrics, and implementation details. We then report aggregate and challenging-scenario comparisons, followed by qualitative analyses of route generation and textual controllability. Finally, component and objective ablations, together with a complexity-weight sensitivity study, assess the roles of the main architectural and training choices.

\subsection{Experimental Setup}
We evaluate on Text-Crowd~\cite{fielddiffusion}, which contains zero to five obstacles and one to three groups, using its official 60/20/20 training, validation, and test split. Each method generates a group-specific $64\times64$ velocity field evaluated in the same $1024\times1024$ simulator. All comparisons use identical predicted starts and goals, normalization, obstacle masking, simulation parameters, and random seeds. We report aggregate results and two challenging subsets. \emph{Obstacle-Rich} aggregates four- and five-obstacle scenes over all group counts; \emph{Interaction-Rich} aggregates two- and three-group scenes over all obstacle counts.

We compare against FieldDiffusion~\cite{fielddiffusion} and an adapted LIIF~\cite{chen2021learning} that regresses velocities from the same conditions and queried grid positions. For the objective ablation, a DDPM variant~\cite{ho2020denoising} retains our encoder and per-position decoder. We follow FieldDiffusion's definitions and thresholds for Average Trajectory Deviation (ATD), Strict Success Rate (SSR), and Relaxed Success Rate (RSR): ATD measures route deviation, whereas SSR and RSR measure navigation success under strict and relaxed criteria. Our encoder produces $64^2$, $32^2$, $16^2$, and $8^2$ features, followed by a six-block per-position decoder; the CLIP encoder remains frozen. We train for 200 epochs with AdamW, a $10^{-4}$ learning rate, batch size 128, two-step gradient accumulation, cosine decay, and 1,000 warm-up steps. Each example uses 1,024 sampled grid positions, and generation uses four Euler steps.

\subsection{Experimental Results}

\begin{table}[htbp]
\centering
\setlength{\tabcolsep}{2pt}
\begin{tabular}{lccc}
\toprule
Method & ATD $\downarrow$ & SSR $\uparrow$ & RSR $\uparrow$ \\
\midrule
FieldDiffusion~\cite{fielddiffusion}
    & 4.060 & 0.9360 & 0.9732 \\
LIIF~\cite{chen2021learning}
    & \underline{2.010} & \underline{0.9739} & \underline{0.9884} \\
\rowcolor{cyan!6} Ours
    & \textbf{1.888} & \textbf{0.9750} & \textbf{0.9894} \\
\bottomrule
\end{tabular}
\caption{Comparison with existing and adapted baselines. Results are averaged over all obstacle-count and group-count settings. Lower ATD is better, while higher SSR and RSR are better. The best and second-best reported results are shown in bold and underlined, respectively.}
\label{tab:main_results}
\end{table}

\paragraph{Comparison with baselines.}
Our method achieves the best performance on all three metrics, as shown in Table~\ref{tab:main_results}. The lower ATD indicates closer adherence to the intended routes, while the best SSR and RSR show that this improvement does not trade off navigation success. Compared with the dense field generation of FieldDiffusion, our method reduces ATD by $53.5\%$ and improves SSR and RSR by $3.90$ and $1.62$ percentage points, respectively. This substantial improvement supports the overall effectiveness of the proposed grid-query framework, which models location-specific velocities and allocates additional training queries to spatially informative positions. Compared with LIIF, our method further reduces ATD by $6.1\%$ and also improves SSR and RSR. Because both methods predict velocities at queried grid positions from the same conditions, this additional reduction supports conditional flow matching over deterministic velocity regression within the query-based formulation.

\begin{table}[htbp]
\centering
\setlength{\tabcolsep}{2pt}
\begin{tabular}{lccc}
\toprule
Method & ATD $\downarrow$ & SSR $\uparrow$ & RSR $\uparrow$ \\
\midrule
\multicolumn{4}{l}{\textit{Obstacle-Rich}} \\
FieldDiffusion~\cite{fielddiffusion}
& 7.690 & 0.8767 & 0.9561 \\
LIIF~\cite{chen2021learning}
& \underline{2.923} & \textbf{0.9678} & \underline{0.9881} \\
\rowcolor{cyan!6} Ours
& \textbf{2.852} & \underline{0.9663} & \textbf{0.9897} \\
\midrule
\multicolumn{4}{l}{\textit{Interaction-Rich}} \\
FieldDiffusion~\cite{fielddiffusion}
& 4.203 & 0.9339 & 0.9712 \\
LIIF~\cite{chen2021learning}
& \underline{2.286} & \underline{0.9718} & \underline{0.9863} \\
\rowcolor{cyan!6} Ours
& \textbf{1.986} & \textbf{0.9736} & \textbf{0.9884} \\
\bottomrule
\end{tabular}
\caption{Performance on two challenging scenarios. Obstacle-Rich includes
scenes with four or five obstacles, whereas Interaction-Rich contains scenes with two or three groups. Lower ATD is better, while higher SSR and RSR are better. The best and second-best results are shown in bold and underlined, respectively.}
\label{tab:complex_scenarios}
\end{table}

\paragraph{Performance on challenging scenarios.}
Our method provides better overall performance across the two challenging subsets, as shown in Table~\ref{tab:complex_scenarios}. When compared with FieldDiffusion, it reduces ATD by $62.9\%$ and $52.7\%$ on Obstacle-Rich and Interaction-Rich scenes, respectively. The corresponding SSR improvements are $8.96$ and $3.97$ percentage points, while the RSR improvements are $3.36$ and $1.72$ percentage points. When compared with LIIF on Obstacle-Rich scenes, our method decreases ATD by $2.4\%$ and increases RSR by $0.16$ percentage points, while SSR is still comparable. On Interaction-Rich scenes, it improves all three metrics, reducing ATD by $13.1\%$ and increasing SSR and RSR by $0.18$ and $0.21$ percentage points. These results show particularly strong overall performance in obstacle-rich and multi-group scenes and indicate that our method yields more accurate trajectories in these challenging scenarios.

\begin{figure}[htbp]
    \centering
    \includegraphics[width=\linewidth]{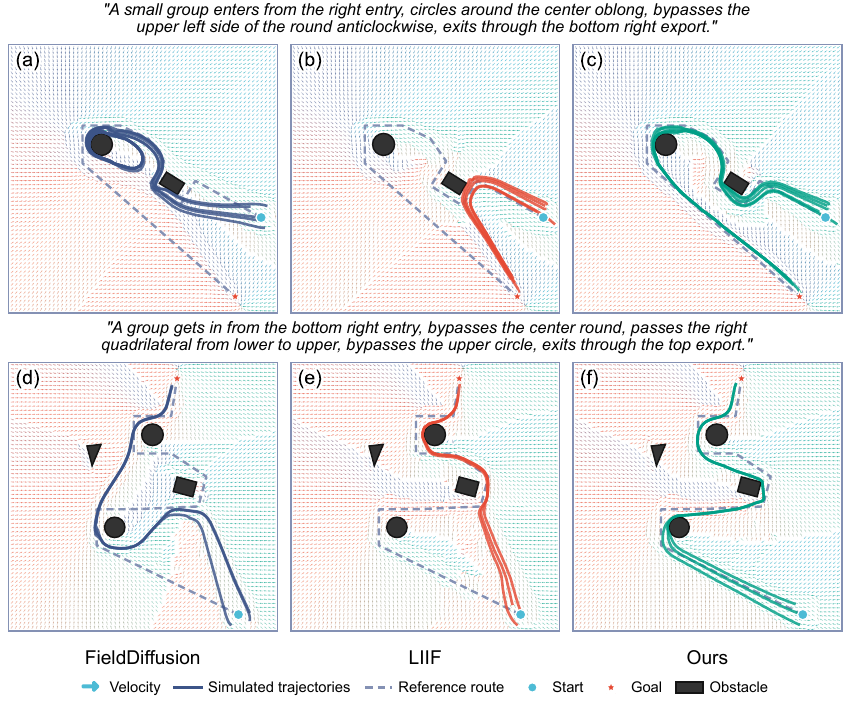}
    \caption{Qualitative comparison of textual controllability.
    The quoted instruction above each row is shared and used by FieldDiffusion
    (a,d), LIIF (b,e), and Ours (c,f) to generate velocity fields. Colored arrows show generated velocities, solid curves are simulated trajectories, and dashed curves are reference routes. Black regions denote obstacles; cyan circles and red stars mark starts and goals, respectively.}
    \label{fig:qualitative_trajectories}
    {\phantomsubcaption\label{fig:qualitative_trajectories-a}}
    {\phantomsubcaption\label{fig:qualitative_trajectories-b}}
    {\phantomsubcaption\label{fig:qualitative_trajectories-c}}
    {\phantomsubcaption\label{fig:qualitative_trajectories-d}}
    {\phantomsubcaption\label{fig:qualitative_trajectories-e}}
    {\phantomsubcaption\label{fig:qualitative_trajectories-f}}
\end{figure}

\paragraph{Qualitative comparison.}
Our method more faithfully align the generated velocity and simulated trajectories with the shared textual description and environmental setting, as illustrated by Figure~\ref{fig:qualitative_trajectories}. In its first row, FieldDiffusion fails to complete the route because inaccurate generated directions accumulate with simulation steps and cause the simulated trajectory to enter a persistent loop. LIIF omits the instructed anticlockwise bypass, whereas our method retains the full turn sequence and reaches the goal. In the second row of Figure~\ref{fig:qualitative_trajectories}, both FieldDiffusion and LIIF produce fields that lead to instruction-inconsistent routes, whereas our method follows the prescribed passage toward the exit. These examples provide a qualitative illustration where the velocity fields that are generated by our method are consistent with localized route constraints in the textual descriptions.

\paragraph{Textual controllability.}

\begin{figure}[htbp]
    \centering
    \includegraphics[width=\linewidth]{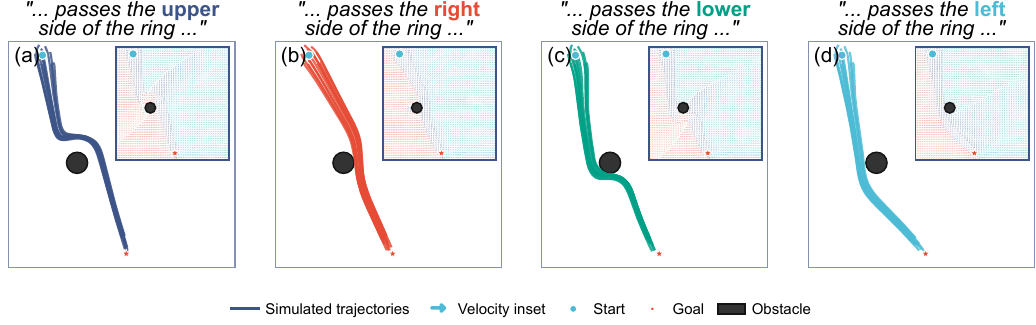}
    \caption{Textual controllability. Only the relational phrase changes: pass the upper~\subref{fig:text_controllability-a}, right~\subref{fig:text_controllability-b}, lower~\subref{fig:text_controllability-c}, or left~\subref{fig:text_controllability-d} side of the center ring. Insets show the generated fields; all agents reach the common goal.}
    \label{fig:text_controllability}
    {\phantomsubcaption\label{fig:text_controllability-a}}
    {\phantomsubcaption\label{fig:text_controllability-b}}
    {\phantomsubcaption\label{fig:text_controllability-c}}
    {\phantomsubcaption\label{fig:text_controllability-d}}
\end{figure}

To examine textual controllability, we visualize the generated trajectories and velocity fields when changing only whether a group passes the left, right, upper, or lower side of the central ring. The layout, start/goal distributions, flow source noise, and simulator seed remain fixed.The controlled examples provide a qualitative illustration of text-based control over spatial motion intent, as shown in Figure~\ref{fig:text_controllability}. Each phrase produces the corresponding obstacle-relative passage in both the local field and simulated route. Since all other inputs are fixed and every variant reaches the common goal, the response is consistent with localized instruction control and also preserves the global navigation task at the same time. The generated velocity fields can correctly response to just a single word change, indicating the effective controllability offered by our method.

\begin{table}[htbp]
\centering
\setlength{\tabcolsep}{6pt}
\begin{tabular}{lccc}
\toprule
Variant & ATD $\downarrow$ & SSR $\uparrow$ & RSR $\uparrow$ \\
\midrule
\rowcolor{cyan!6} Full model
    & \textbf{1.888} & \textbf{0.9750} & \textbf{0.9894} \\
w/o SDF condition
    & 2.038 & 0.9731 & 0.9884 \\
w/o multi-scale features
    & 2.117 & 0.9714 & 0.9882 \\
Diffusion objective
    & 2.049 & 0.9733 & 0.9885 \\
\bottomrule
\end{tabular}
\caption{Ablations. We remove SDF or multi-scale features from the full model, or replace flow matching with a diffusion objective while retaining the local query-based architecture. Results are averaged over all evaluation settings. Lower ATD is better, while higher SSR and RSR are better.}
\label{tab:ablation}
\end{table}

\paragraph{Component and objective ablations.}
All three ablations reduce performance, supporting the SDF condition, multi-scale context, and flow-matching objective, as shown in Table~\ref{tab:ablation}. Removing SDF increases ATD from $1.888$ to $2.038$, and also decrease SSR and RSR, indicating that geometrical information is critical in generating plausible crowd trajectories. Removing multi-scale features raises it to $2.117$ and also lowers both success rates. This indicates that understanding environment is essential in crowd simulation. Replacing flow matching with DDPM raises ATD to $2.049$ under the same encoder and decoder and also reduces SSR and RSR changes. It shows that flow matching is more suitable for modelling velocity fields. Among the component ablations, removing multi-scale features causes the largest ATD increase, from $1.888$ to $2.117$ ($12.1\%$), suggesting that combining local geometry with broader route context is particularly important.

\begin{table}[htbp]
\centering
\setlength{\tabcolsep}{8pt}
\begin{tabular}{lccc}
\toprule
Variant & ATD $\downarrow$ & SSR $\uparrow$ & RSR $\uparrow$ \\
\midrule
\rowcolor{cyan!6} Ours
    & \textbf{1.888} & \textbf{0.9750} & \textbf{0.9894} \\
Higher MDS
    & 1.987 & 0.9738 & 0.9888 \\
Lower MDS
    & \underline{1.930} & \textbf{0.9750} & \underline{0.9891} \\
Higher PDS
    & 1.931 & \underline{0.9748} & 0.9886 \\
Lower PDS
    & 2.019 & 0.9734 & 0.9884 \\
Higher GDS
    & 2.005 & 0.9742 & 0.9887 \\
Lower GDS
    & 1.954 & 0.9747 & 0.9889 \\
\bottomrule
\end{tabular}
\caption{Sensitivity to the MDS, PDS, and GDS weights in the complexity-aware query distribution. Ours uses the default weights $(w_m,w_p,w_g)=(0.65,0.21,0.14)$; remaining variants increase or decrease the indicated component relative to this setting. Results are averaged over all evaluations.}
\label{tab:weights}
\end{table}

\paragraph{Complexity-weight sensitivity.}
The current complexity weights provide the best overall balance across all three metrics, as shown in Table~\ref{tab:weights}. Every tested perturbation increases ATD relative to the default value of $1.888$, with degradations ranging from $2.2\%$ to $6.9\%$. Increasing the MDS weight raises ATD to $1.987$ ($5.2\%$), whereas decreasing it gives the second-best ATD of $1.930$ ($2.2\%$). This asymmetry suggests that the default already places substantial emphasis on local motion derivatives and that further emphasizing them overweights sharp local changes. PDS shows the opposite sensitivity: increasing its weight produces an ATD of $1.931$ ($2.3\%$ worse), while decreasing it causes the largest degradation to $2.019$ ($6.9\%$). The result shows the effectiveness of retaining sufficient emphasis on deviations from direct goal seeking, which capture route-level structure that MDS alone does not represent. For GDS, increasing and decreasing its weight raise ATD to $2.005$ and $1.954$, respectively, corresponding to degradations of $6.2\%$ and $3.5\%$. The two-sided degradation supports assigning local directional diversity a smaller but non-negligible role rather than allowing it to dominate the sampling distribution.

\section{Conclusion}

We presented complexity-aware local flow matching for text-guided crowd velocity field generation. Motivated by empirical evidence that crowd fields are locally coherent but spatially heterogeneous, our method generates velocities at queried grid positions while sharing multi-scale scene context and textual descriptions across the field. A target-derived complexity distribution concentrates training queries on motion transitions, deviations from direct goal seeking, and locally diverse directions. Experiments show the superiority of our method, achieving lower trajectory deviation and higher navigation success than other methods. The component, objective, and weight studies further shows the effectiveness of signed-distance geometry, multi-scale context, flow matching, and the balanced complexity formulation.

\paragraph{Limitations and Future Work}
The current evaluation is limited to a synthetic dataset whose velocity fields are collected under a fixed two-dimensional grid resolution. The synthetic data may not be representative enough to cover diverse and complex collective behaviours in the real world. However, collecting accurate trajectories of each agent in a crowd presents a non-trival challenge and sometimes becomes even impossible when the number of agents scales up in crowds. Another limitation is that each group-specific field is generated separately and interactions among groups are handled only by the downstream simulator. Future work will study joint generation for interacting groups, and evaluation on realistic or real-world crowd scenarios when real-world crowd data is available.

\bibliography{main}


\end{document}